\pdfoutput=1  % arXiv: compile with pdflatex
\documentclass{article}

\usepackage{microtype}
\usepackage{graphicx}
\usepackage{subcaption}
\usepackage{booktabs} % for professional tables

\usepackage{hyperref}

\usepackage[preprint]{icml2027}    % preprint, e.g. arXiv
\hypersetup{pdfsubject={}}         % the style writes the ICML proceedings into the PDF subject in every mode

\usepackage{amsmath}
\usepackage{amssymb}
\usepackage{mathtools}
\usepackage{amsthm}
\usepackage[capitalize,noabbrev]{cleveref}

\usepackage{multirow}
\usepackage{colortbl}
\usepackage{pifont}
\usepackage{flafter}

\icmltitlerunning{VDASplat: Feed-Forward Viewpoint-Guided Decoupled Adaptation and Rendering}

\begin{document}

\twocolumn[
  %%%%%%%%% TITLE
  \icmltitle{VDASplat: Feed-Forward Viewpoint-Guided Decoupled \\ Adaptation and Rendering}

  %%%%%%%%% AUTHORS (printed only with the [accepted] option; hidden in the blind version)
  \begin{icmlauthorlist}
    \icmlauthor{Zhijie Zheng}{ucd}
    \icmlauthor{Xinhao Xiang}{ucd}
    \icmlauthor{Jiawei Zhang}{ucd}
  \end{icmlauthorlist}

  % ICML asks for Department, University, City, State/Region, Country
  \icmlaffiliation{ucd}{Department of Computer Science, University of California, Davis, Davis, CA, USA}

  \icmlcorrespondingauthor{Zhijie Zheng}{zhjzheng@ucdavis.edu}

  % Keywords populate the PDF metadata only; they are not shown in the document
  \icmlkeywords{Novel View Synthesis, 3D Gaussian Splatting, Feed-Forward 3D Reconstruction, 3D Foundation Models, Self-Supervised Learning}

  %%%%%%%%% TEASER (spans both columns; braces hide the ] of the options from \twocolumn[...])
  {\begin{center}
    \includegraphics[width=0.80\textwidth]{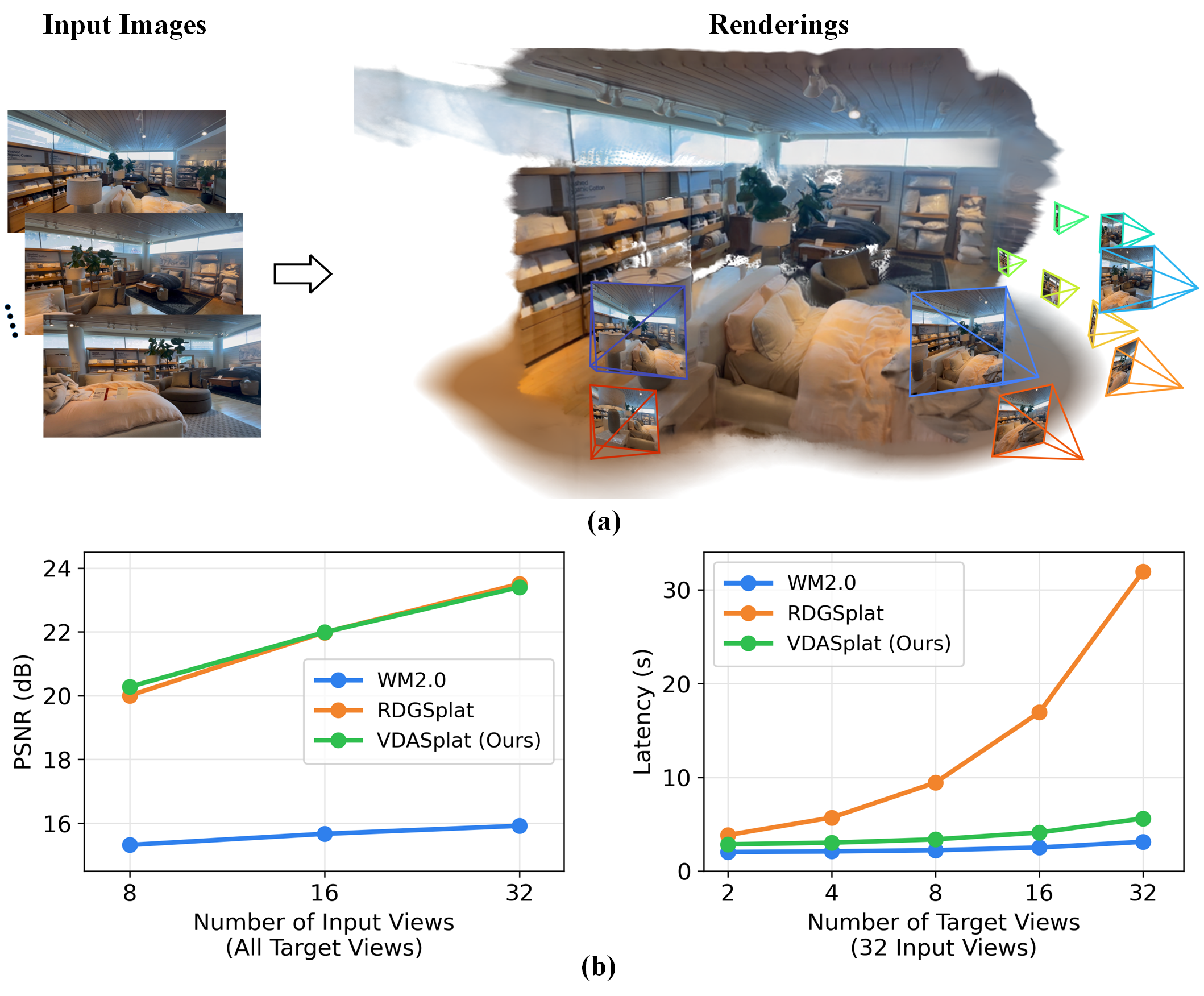}
    \captionof{figure}{\textbf{Novel view synthesis from many input views.} (a) Given the input images of a scene, our method renders novel views at all its target viewpoints. (b) On a DL3DV test subset, RDGSplat and our method keep improving their rendering quality with more input views, while the frozen WM2.0 barely changes (left). By sharing one adaptation among all target viewpoints, our method stays within twice the latency of WM2.0, whereas RDGSplat adapts WM2.0 to each target viewpoint and slows down linearly (right).}
    \label{fig:teaser}
  \end{center}}

  \vskip 0.3in
]

% Required even if empty; must follow the closing bracket of \twocolumn[...]
\printAffiliationsAndNotice{}

\begin{abstract}
3D foundation models enable efficient feed-forward reconstruction by predicting cameras and geometry from many images in a single pass.
However, we find that the rendering quality of a frozen foundation model barely improves with additional input views.
Adapting its representation to each target viewpoint alleviates this issue, but the adaptation and Gaussian decoding are then performed separately for every viewpoint, which incurs a cost proportional to the number of target viewpoints.
To this end, we propose VDASplat, a feed-forward framework that shares one adaptation among all target viewpoints of a scene and renders each viewpoint separately.
In particular, we devise Adaptive Multi-Viewpoint Aggregation to condition this shared adaptation on all target viewpoints.
Then, Viewpoint-wise Gaussian Modulation is introduced to decode the Gaussians once and adjust their attributes for each viewpoint.
Extensive experiments on DL3DV and Mip-NeRF 360 show that the pose-free VDASplat achieves superior rendering quality compared with feed-forward methods taking ground-truth cameras as input, and generalizes beyond its training domain.
On DL3DV with 16 input views, it renders all target viewpoints of a scene in only 4.12~s, compared with 22.28~s for per-viewpoint adaptation.
\end{abstract}

\section{Introduction}
\label{sec:intro}

\begin{figure}[t]
  \centering
  \includegraphics[width=\linewidth]{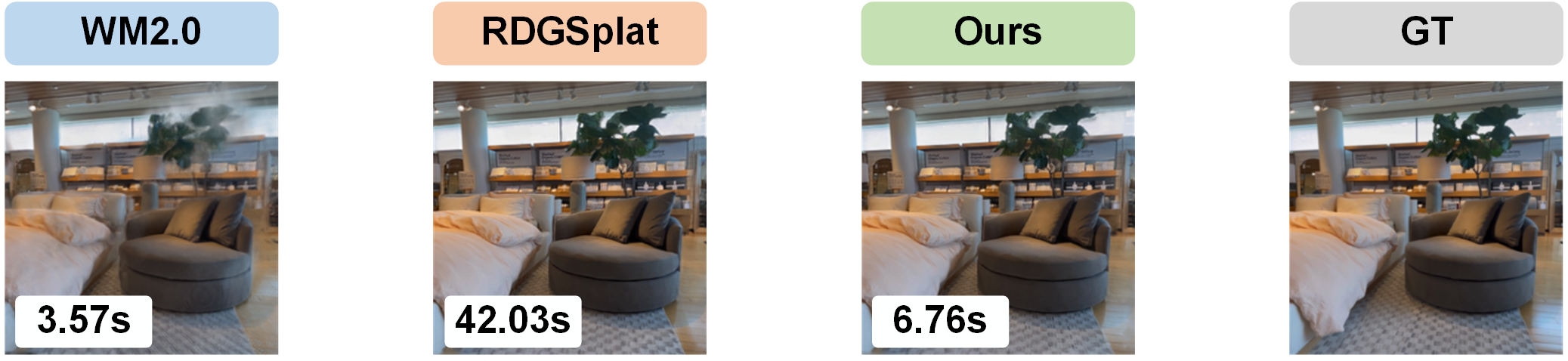}
  \caption{\textbf{Quality and latency of per-viewpoint adaptation.} Our method renders as well as RDGSplat in a fraction of its time. Numbers denote the latency of rendering all target viewpoints.}
  \label{fig:one_view}
\end{figure}

%%%% ---- Table 1 ----
\begin{table}[t]
\caption{\textbf{Geometric annotation requirements of different \mbox{methods}.} Init. denotes the pretrained model used for initialization. Required ground-truth poses are marked with \checkmark, and inference follows the protocol of ZipSplat.}
\label{tab:annotation}
\centering
\setlength{\tabcolsep}{6pt}
\renewcommand{\arraystretch}{1.2}
\resizebox{\linewidth}{!}{
\begin{tabular}{ll|c|cc}
\toprule[1pt]
\multirow{2}{*}{\textbf{Method}} & \multirow{2}{*}{\textbf{Init.}} & \textbf{Training} & \multicolumn{2}{c}{\textbf{Inference}} \\
\cmidrule(lr){3-3} \cmidrule(lr){4-5}
& & Pose & Context pose & Target pose \\
\midrule[0.6pt]
DepthSplat & DA-V2 + UniMatch & \checkmark & \checkmark & \checkmark \\
YoNoSplat & $\pi^3$ & \checkmark & \ding{55} & \checkmark \\
ZipSplat & DA3-Giant & \checkmark & \ding{55} & \checkmark \\
\midrule[0.6pt]
AnySplat & VGGT & \ding{55} & \ding{55} & \checkmark \\
RDGSplat & WM2.0 & \ding{55} & \ding{55} & \ding{55} \\
\rowcolor{gray!12}
\textbf{Ours} & RDGSplat & \ding{55} & \ding{55} & \ding{55} \\
\bottomrule[1pt]
\end{tabular}
}
\end{table}

With the rapid development of virtual reality and robotics, novel view synthesis from captured images has become an essential task in 3D vision~\citep{yu2021pixelnerf, charatan2024pixelsplat, jin2024lvsm}.
Traditional methods like NeRF~\citep{mildenhall2021nerf, barron2021mipnerf, muller2022instant, barron2023zipnerf} and 3DGS~\citep{kerbl20233d, yu2024mipsplatting, huang20242dgs} achieve high-fidelity renderings but require a time-consuming optimization for each scene.
Recent 3D foundation models like VGGT~\citep{wang2025vggt} and WorldMirror 2.0 (WM2.0)~\citep{team2026hy} have shown strong performance by predicting cameras and geometry directly from unposed images, producing accurate reconstructions without per-scene optimization~\citep{wang2024dust3r, leroy2024mast3r, wang2026pi3, lin2025depth, keetha2025mapanything}.
In particular, WM2.0 trains a 3D Gaussian head on its frozen backbone to render novel views, thus preserving its depth and camera predictions.

However, we find that feeding more input views to WM2.0 barely improves its renderings, as illustrated in the left plot of \cref{fig:teaser}(b).
This indicates that the additional observations provided by more views are not effectively exploited for rendering.
Existing approaches to improving the rendering of foundation models include fine-tuning the model and adapting its representation to each target viewpoint.

Recent works~\citep{jiang2025anysplat, ye2025yonosplat, veicht2026zipsplat, yu2026splatanything} fine-tune the whole foundation model with rendering losses, which yields novel views of much higher quality than keeping it frozen~\citep{szymanowicz2026lagernvs}.
However, these methods require large-scale training to update the backbone, thus inevitably incurring a heavy computational burden~\citep{kim2026finesplat}.
Furthermore, updating the foundation model, which is pretrained for 3D reconstruction, can degrade its depth and camera predictions~\citep{zheng2026rdgsplat}.
Besides, as shown in \cref{tab:annotation}, most of these methods require ground-truth poses in training.
This raises the annotation cost for training scenes.

Alternatively, RDGSplat~\citep{zheng2026rdgsplat} keeps the foundation model frozen and adapts its representation to each target viewpoint, enabling self-supervised training without altering the depth and camera predictions.
Specifically, a target-conditioned adapter is introduced to recompute the representation of the input views for each target viewpoint, from which Gaussians are decoded.
As shown in the left plot of \cref{fig:teaser}(b), the resulting renderings are clearly better than those of the frozen WM2.0, with a margin that widens as more input views are given.
Despite the success, the adaptation and Gaussian decoding are performed separately for each target viewpoint.
Such per-viewpoint processing leads to a latency that grows linearly with the number of target viewpoints~\citep{szymanowicz2026lagernvs, sun2026dvsm}, as illustrated in the right plot of \cref{fig:teaser}(b).
Moreover, each adaptation involves all input views and is thus very costly in scenarios with many input views.
Compared with the frozen WM2.0 in \cref{fig:one_view}, RDGSplat achieves much better rendering quality at the cost of a substantially higher latency.

In this paper, we propose VDASplat, a feed-forward framework that alleviates this cost by decoupling the adaptation from the rendering of individual target viewpoints.
We observe that this cost stems from per-viewpoint adaptations that process the same input views and differ only in their conditions.
Therefore, an effective solution should serve all target viewpoints of a scene with a single adaptation and recover the information specific to each viewpoint without a separate Gaussian decoding.
To this end, Adaptive Multi-Viewpoint Aggregation (AMVA) is devised to adapt the frozen backbone once under the conditions of all target viewpoints and to restore a feature for each viewpoint.
Then, Viewpoint-wise Gaussian Modulation (VGM) is presented to adjust the rotation, scale, color and opacity of the shared Gaussians according to each viewpoint feature.
Based on the above designs, our method requires only one adaptation per scene, and the foundation model with its original depth and camera heads remains frozen.
It can be seen in \cref{fig:teaser}(b) and \cref{fig:one_view} that our method achieves rendering quality comparable to RDGSplat at a fraction of its latency.

Our main contributions are summarized as follows:
\begin{itemize}
  \item We propose a self-supervised feed-forward framework VDASplat to decouple adaptation from rendering, so that a frozen 3D foundation model is adapted once for all target viewpoints of a scene.
  \item We design AMVA to aggregate the conditions of all target viewpoints, which enables a single adaptation per scene and restores the feature of each viewpoint.
  \item We introduce VGM, which modulates the shared Gaussians with viewpoint features, so as to eliminate the need for separate Gaussian decoding per viewpoint.
  \item Experiments on DL3DV and Mip-NeRF 360 demonstrate that our method surpasses the rendering quality of feed-forward methods taking ground-truth cameras as input and generalizes beyond its training domain, while substantially reducing the latency of per-viewpoint adaptation.
\end{itemize}

\section{Related Work}
\label{sec:related}

\begin{figure*}[t]
  \centering
  \includegraphics[width=\linewidth]{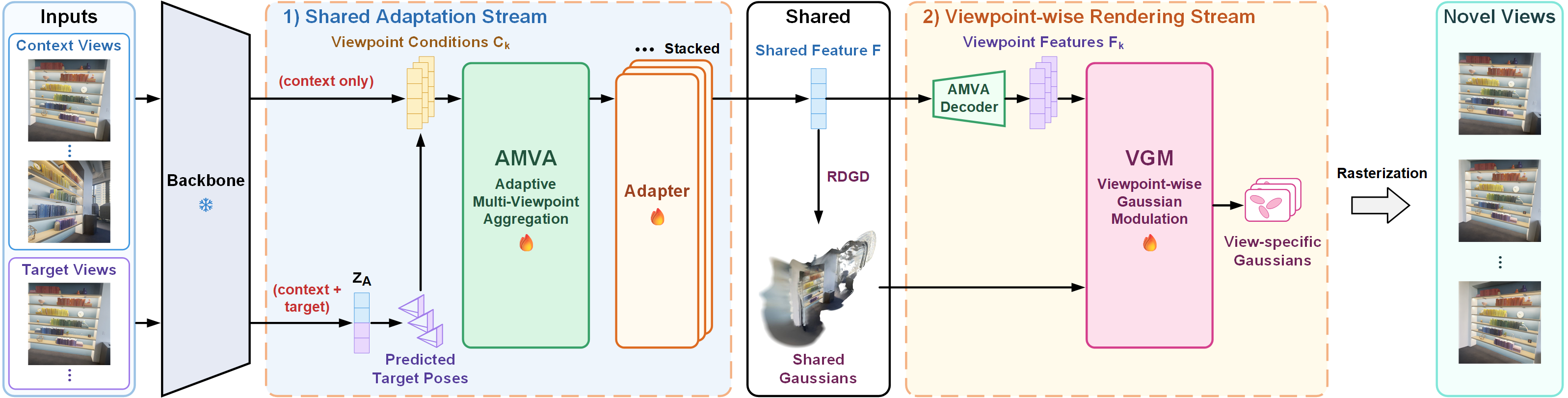}
  \caption{\textbf{Overall framework of VDASplat.} The input context and target views are first fed into the frozen backbone to predict the target poses, on which the condition of each target viewpoint is built. Then AMVA aggregates these conditions into a joint condition, under which the adapter runs the backbone once on the context views. Both RDGD and the decoder take the shared feature from the adapter, producing the shared Gaussians and the viewpoint features, respectively. Finally, VGM modulates the shared Gaussians with each viewpoint feature to obtain view-specific Gaussians, which are rasterized into novel views.}
  \label{fig:framework}
\end{figure*}

\subsection{Feed-Forward Novel View Synthesis}

NeRF~\citep{mildenhall2021nerf, barron2021mipnerf, barron2022mip, muller2022instant, barron2023zipnerf} and 3DGS~\citep{kerbl20233d, yu2024mipsplatting, huang20242dgs, lu2024scaffold} produce photorealistic renderings but optimize each scene individually, which motivates feed-forward approaches~\citep{yu2021pixelnerf, wang2021ibrnet, chen2021mvsnerf, sajjadi2022srt, hong2024lrm, zhang2024gslrm, zheng2026prism}. pixelSplat~\citep{charatan2024pixelsplat} regresses pixel-aligned Gaussians from pairs of posed images, and MVSplat~\citep{chen2024mvsplat} estimates their positions with a cost volume. NoPoSplat~\citep{ye2025no} predicts Gaussians in a canonical coordinate frame from unposed images, while SelfSplat~\citep{kang2025selfsplat}, SPFSplat~\citep{huang2025no} and NAS3R~\citep{huang2026none} learn them through self-supervision. Long-LRM~\citep{chen2025longlrm}, ZPressor~\citep{wang2025zpressor} and GrapeSplat~\citep{lu2026grapesplat} extend feed-forward reconstruction to dense context views. Despite the effectiveness of these methods, limited scalability~\citep{xu2026canonicalgs} remains the key obstacle to their application, particularly for dense context views~\citep{xu2026avsplat}.

\subsection{3D Foundation Models for Rendering}

3D foundation models have recently gained popularity in 3D reconstruction from images~\citep{wang2024dust3r, leroy2024mast3r, yang2025fast3r} or video streams~\citep{wang2025spann3r, wang2025continuous, wu2025point3r, chen2025ttt3r, zheng2026ttsa3r}. WM2.0~\citep{team2026hy} equips a shared backbone with prediction heads that jointly estimate pointmaps, depth, normals and cameras. For rendering, these models mainly rely on a Gaussian head, which is trained on the frozen backbone in WM2.0 and jointly with the backbone in Depth Anything 3 (DA3)~\citep{lin2025depth}. Nevertheless, end-to-end fine-tuning is found necessary to achieve satisfying rendering quality~\citep{szymanowicz2026lagernvs}. Accordingly, AnySplat~\citep{jiang2025anysplat}, YoNoSplat~\citep{ye2025yonosplat}, ZipSplat~\citep{veicht2026zipsplat} and SplatAnything~\citep{yu2026splatanything} fine-tune VGGT~\citep{wang2025vggt}, $\pi^3$~\citep{wang2026pi3}, DA3 and a second backbone initialized from WM2.0, respectively. However, the fine-tuned backbones can yield worse depth and camera predictions than the original models~\citep{zheng2026rdgsplat}. Conversely, our method preserves the predictions of the frozen foundation model, keeping it usable for depth and camera estimation, and requires no geometric annotations in training.

\subsection{Viewpoint-Conditioned Rendering}

The above methods predict one fixed set of Gaussians without target viewpoint information, which limits their adaptability to individual viewpoints. To address this problem, ViewSplat~\citep{jeong2026viewsplat} and UniqueSplat~\citep{song2025uniquesplat} propose to adapt Gaussians to each target viewpoint through view-dependent residuals and a view-conditioned hypernetwork, respectively. Nevertheless, in both methods the scene representation is computed before the target viewpoint enters, and thus remains identical for all viewpoints. Conditioning the representation itself would require rerunning the dense network for each target viewpoint. RDGSplat~\citep{zheng2026rdgsplat} and LVSM-based decoders~\citep{jin2024lvsm, szymanowicz2026lagernvs, sun2026dvsm, lin2026ttb, chen2026lvspm} do condition a heavy network on each target viewpoint, but their cost grows linearly with the viewpoint count. Our method instead conditions the representation once on all target viewpoints and derives the Gaussians of every viewpoint from a single decoding.

\section{Method}
\label{sec:method}

In this section, we elaborate on the architecture of VDASplat. As shown in \cref{fig:framework}, our method is composed of two streams: 1) a shared adaptation stream with AMVA, and 2) a viewpoint-wise rendering stream with VGM. These two streams decouple adaptation from rendering: the former shares one backbone adaptation among multiple target viewpoints, and the latter modulates the shared Gaussians for each of them. In this way, our method can retain the rendering quality of per-viewpoint adaptation while dramatically reducing its inference latency.

\subsection{Preliminaries}
\label{sec:prelim}

We first present the background on camera prediction with a frozen 3D foundation model and on adapting its representation to target viewpoints. Given $N$ context images $\mathcal{I}=\{I_i\}_{i=1}^{N}$ and $K$ target images $\mathcal{I}^{t}=\{I^{t}_k\}_{k=1}^{K}$, the frozen foundation model $f$ jointly encodes them into $\mathbf{z}_A$, from which its camera head $h$ predicts context cameras $\{\pi_i\}$ and target cameras $\{\pi^{t}_k\}$:
\begin{equation}
  \mathbf{z}_A = f\big(\mathcal{I}\cup\mathcal{I}^{t}\big), \qquad
  \big(\{\pi_i\}, \{\pi^{t}_k\}\big) = h(\mathbf{z}_A).
  \label{eq:camera}
\end{equation}
Note that only the context images generate Gaussians, while the target images influence the rendering through the predicted cameras. A previous study~\citep{zheng2026rdgsplat} has pointed out that adapting the representation of a frozen foundation model to each target viewpoint improves its rendering quality. Based on the predicted cameras, a condition $\mathbf{C}_k$ is constructed for each target viewpoint $k$ by Fourier-encoding, for every context patch, its Plücker rays, high-frequency content and projected state in viewpoint $k$. The latter two record the detail removed by low-pass filtering and the location of the patch in viewpoint $k$, respectively. A target-conditioned adapter recomputes the context representation $\mathbf{z}_k$ under $\mathbf{C}_k$ and adapts it at each layer $l\in\Omega$:
\begin{equation}
  \begin{gathered}
    \tilde{\mathbf{z}}^{l}_k = f^{l}\big(\mathbf{z}^{l}_k\big), \\
    \mathbf{z}^{l+1}_k = \tilde{\mathbf{z}}^{l}_k + \boldsymbol{\gamma}^{l}\odot B^{l}\big(\tilde{\mathbf{z}}^{l}_k + \mathrm{MLP}^{l}(\mathbf{C}_k)\big),
  \end{gathered}
  \label{eq:tca}
\end{equation}
where $\Omega$ is the set of adapted layers, $f^{l}$ is the $l$-th frozen layer, $B^{l}$ is initialized from $f^{l}$, and $\boldsymbol{\gamma}^{l}$ is a learnable per-channel scale. Then, render-dedicated geometry decoding (RDGD) lifts $\mathbf{z}_k$ into Gaussians $\mathcal{G}_k$, which are rasterized by $\mathcal{R}$:
\begin{equation}
  \mathcal{G}_k = \mathcal{D}\big(\mathbf{z}_k, \{\pi_i\}\big), \qquad
  \hat{I}_k = \mathcal{R}\big(\mathcal{G}_k, \pi^{t}_k\big),
  \label{eq:rdgd}
\end{equation}
where $\mathcal{D}$ denotes RDGD, which reads $\mathbf{z}_k$ at four intermediate layers, predicts a depth map for rendering, and unprojects it with the context cameras into Gaussian positions. Meanwhile, rather than updating the camera head, a residual pose head attends from $\mathbf{z}_A$ to $\mathbf{z}_k$ and corrects the translations of the predicted cameras, which then serve as $\{\pi_i\}$ and $\pi^{t}_k$ in \cref{eq:rdgd}. The projected state ties $\mathbf{C}_k$ to a single target viewpoint, which makes $\mathbf{z}_k$ and $\mathcal{G}_k$ specific to viewpoint $k$. Consequently, both the adaptation and the RDGD decoding are performed separately for every target viewpoint, and the inference latency increases linearly as more target viewpoints are rendered.

\subsection{Adaptive Multi-Viewpoint Aggregation}
\label{sec:amva}

\begin{figure}[t]
  \centering
  \includegraphics[width=\linewidth]{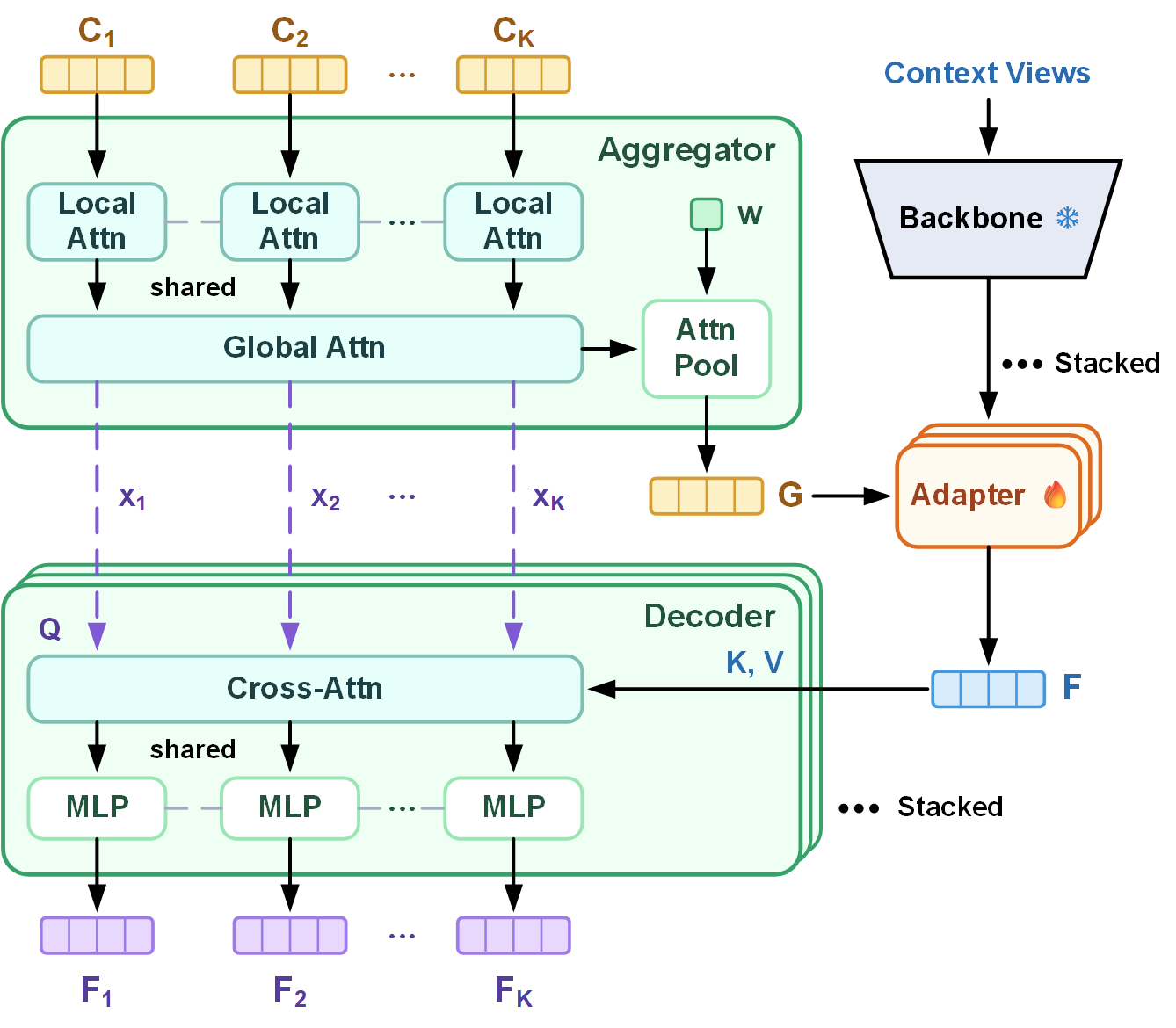}
  \caption{\textbf{Illustration of Adaptive Multi-Viewpoint Aggregation.} It fuses all conditions into a joint condition by attention within and across viewpoints, and decodes each viewpoint feature.}
  \label{fig:amva}
\end{figure}

\begin{figure}[t]
  \centering
  \includegraphics[width=\linewidth]{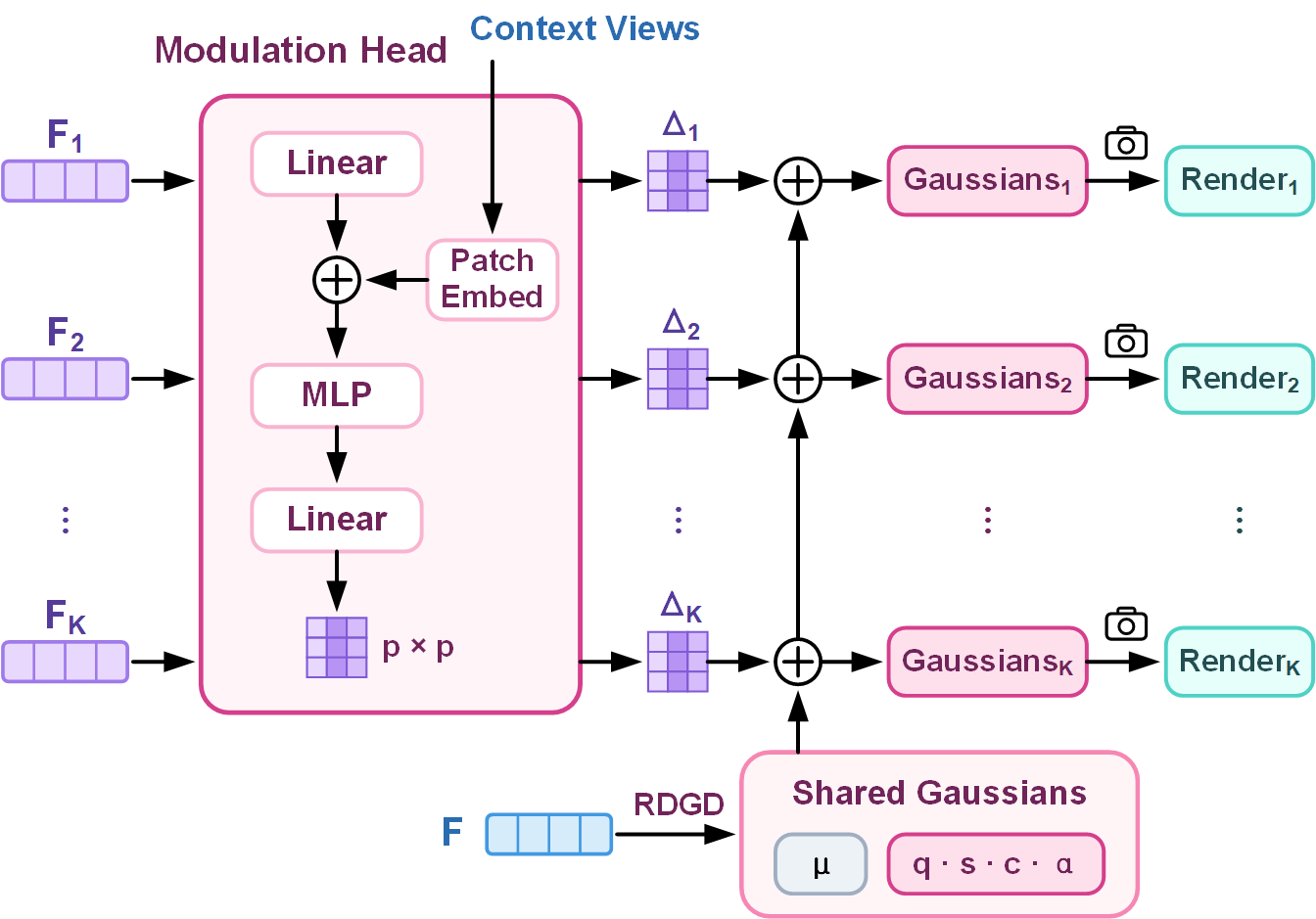}
  \caption{\textbf{Illustration of Viewpoint-wise Gaussian Modulation.} Per-pixel residuals are generated from each viewpoint feature to modify all attributes of the shared Gaussians except their positions.}
  \label{fig:vgm}
\end{figure}

To share one adaptation among all target viewpoints, a naive way is to adapt the context representation under the average of their conditions (compared in Appendix~\ref{app:aggregation}). However, the average assigns equal weights to all viewpoints and discards the information specific to each of them. To this end, we introduce AMVA to aggregate the conditions adaptively into a single condition and to recover viewpoint-specific features after the shared adaptation. As shown in \cref{fig:amva}, AMVA consists of an aggregator and a decoder, which run before and after the shared adaptation, respectively. Specifically, the aggregator $\mathcal{A}$ maps the conditions of the $K$ target viewpoints to a joint condition $\mathbf{G}$ and a feature $\mathbf{x}_k$ for each viewpoint:
\begin{equation}
  \big(\mathbf{G}, \{\mathbf{x}_k\}_{k=1}^{K}\big) = \mathcal{A}\big(\{\mathbf{C}_k\}_{k=1}^{K}\big).
  \label{eq:aggregator}
\end{equation}
To begin with, each condition $\mathbf{C}_k$ is embedded by an MLP and processed by self-attention across its context patches, with parameters shared among viewpoints. Next, self-attention across the $K$ viewpoints is applied at each context patch, so that every viewpoint attends to the others. Then, a learnable query $\mathbf{w}$ pools the viewpoints at each patch $m$, followed by an MLP:
\begin{equation}
  \mathbf{G}^{m} = \mathrm{MLP}\Big(\mathrm{Attn}\big(\mathbf{w}, \{\mathbf{e}^{m}_k\}_{k=1}^{K}\big)\Big),
  \label{eq:pool}
\end{equation}
where $\mathbf{e}^{m}_k$ denotes the feature of viewpoint $k$ at patch $m$, serving as both key and value. As the pooling weights are predicted from $\mathbf{e}^{m}_k$ and sum to one, each viewpoint contributes according to its condition, and the scale of $\mathbf{G}$ does not grow with $K$. Subsequently, the adapter takes $\mathbf{G}$ instead of $\mathbf{C}_k$ in \cref{eq:tca} and adapts the context representation only once, yielding the feature $\mathbf{F}$ shared by all target viewpoints. Likewise, the residual pose head attends to $\mathbf{F}$ instead of $\mathbf{z}_k$ and thus predicts the translation corrections of all cameras at once. Although $\mathbf{F}$ is computed under the conditions of all target viewpoints, it is identical for each of them and lacks the information that distinguishes them. Therefore, the decoder restores this information from $\mathbf{x}_k$, which the aggregator obtains by passing $\mathbf{C}_k$ alone through its attention layers. The decoder operates at the four layers read by RDGD, producing the viewpoint feature $\mathbf{F}_k=\{\mathbf{F}^{r}_k\}_{r=1}^{4}$ from $\mathbf{F}=\{\mathbf{F}^{r}\}_{r=1}^{4}$ with $\mathbf{x}^{1}_k=\mathbf{x}_k$ as its initial state:
\begin{equation}
  \begin{gathered}
    \mathbf{u}^{r}_k = \Phi^{r}\big([\mathbf{F}^{r}; \mathbf{x}^{r}_k], \mathbf{F}^{r}\big), \\
    \mathbf{F}^{r}_k = \mathbf{F}^{r} + \mathrm{MLP}^{r}_{o}\big(\mathbf{u}^{r}_k\big), \qquad
    \mathbf{x}^{r+1}_k = \mathbf{x}^{r}_k + \mathbf{u}^{r}_k,
  \end{gathered}
  \label{eq:decoder}
\end{equation}
where $\Phi^{r}$ is a cross-attention block with queries $[\mathbf{F}^{r}; \mathbf{x}^{r}_k]$ and keys and values $\mathbf{F}^{r}$, and $\mathrm{MLP}^{r}_{o}$ is an output MLP. In this way, the backbone is adapted once for all target viewpoints, and each viewpoint passes only through the lightweight decoder to obtain its feature $\mathbf{F}_k$ for VGM.

\subsection{Viewpoint-wise Gaussian Modulation}
\label{sec:vgm}

%%%% ---- Table 2 ----
\begin{table*}[t]
\caption{\textbf{Novel view synthesis on DL3DV (16 and 32 views) and RealEstate10K (6 views).} ``Posed'' methods take ground-truth context cameras as input, while ``Sup.'' and ``Self'' methods are trained with and without ground-truth poses, respectively. ``w/o TokenBA'' and ``w/o TTO'' denote ZipSplat and TokenGS without their test-time optimization, so that all methods are compared in feed-forward versions. Baselines marked with $\dagger$ are reproduced based on the officially released code, and the others are quoted from ZipSplat~\citep{veicht2026zipsplat}. The best and second best results among Posed and Sup. methods and among Self methods are marked as bold and underlined, respectively.}
\label{tab:dl3dv}
\centering
\setlength{\tabcolsep}{6pt}
\renewcommand{\arraystretch}{1.2}
\resizebox{\linewidth}{!}{
\begin{tabular}{lcc|ccc|ccc|ccc}
\toprule[1pt]
\multirow{2}{*}{\textbf{Method}} & \multirow{2}{*}{\textbf{Init.}} & \multirow{2}{*}{\textbf{Type}}
& \multicolumn{3}{c|}{\textbf{DL3DV 16 views}} & \multicolumn{3}{c|}{\textbf{DL3DV 32 views}}
& \multicolumn{3}{c}{\textbf{RealEstate10K 6 views}} \\
\cmidrule(lr){4-6} \cmidrule(lr){7-9} \cmidrule(lr){10-12}
& & & PSNR $\uparrow$ & SSIM $\uparrow$ & LPIPS $\downarrow$
    & PSNR $\uparrow$ & SSIM $\uparrow$ & LPIPS $\downarrow$
    & PSNR $\uparrow$ & SSIM $\uparrow$ & LPIPS $\downarrow$ \\
\midrule[0.6pt]
\midrule[0.6pt]
DepthSplat & DA-V2 + UniMatch & Posed & 19.64 & \underline{0.660} & 0.278 & 18.61 & 0.623 & 0.318 & 24.62 & \textbf{0.873} & \underline{0.138} \\
ZPressor & DepthSplat & Posed & 18.44 & 0.575 & 0.339 & 18.34 & 0.569 & 0.344 & 24.89 & 0.864 & 0.141 \\
VolSplat & DA-V2 & Posed & 15.42 & 0.385 & 0.565 & 15.64 & 0.399 & 0.560 & 22.98 & 0.807 & 0.230 \\
GlobalSplat & scratch & Posed & 15.48 & 0.397 & 0.630 & 15.68 & 0.402 & 0.625 & 23.68 & 0.782 & 0.232 \\
TokenGS w/o TTO & scratch & Posed & 20.16 & 0.614 & 0.433 & 20.46 & 0.626 & 0.428 & \underline{26.57} & \underline{0.865} & 0.199 \\
DA3 & DINOv2 & Sup. & 20.34 & 0.652 & \underline{0.276} & 20.82 & \underline{0.673} & \underline{0.255} & 21.37 & 0.726 & 0.229 \\
YoNoSplat & $\pi^3$ & Sup. & \underline{20.36} & 0.638 & 0.299 & \underline{20.89} & 0.664 & 0.278 & 25.05 & 0.830 & 0.154 \\
ZipSplat w/o TokenBA & DA3-Giant & Sup. & \textbf{22.61} & \textbf{0.725} & \textbf{0.213} & \textbf{23.65} & \textbf{0.763} & \textbf{0.182} & \textbf{26.86} & 0.856 & \textbf{0.134} \\
WM2.0$^\dagger$ & WM2.0 & Sup. & 15.83 & 0.480 & 0.462 & 16.15 & 0.504 & 0.448 & 21.86 & 0.773 & 0.216 \\
\midrule[0.6pt]
AnySplat & VGGT & Self & 18.40 & 0.559 & 0.314 & 19.60 & 0.603 & 0.283 & 22.60 & 0.791 & 0.189 \\
RDGSplat$^\dagger$ & WM2.0 & Self & \underline{21.74} & \underline{0.713} & \underline{0.234} & \underline{23.35} & \underline{0.768} & \underline{0.190} & \underline{26.07} & \underline{0.868} & \underline{0.145} \\
\rowcolor{gray!12}
\textbf{Ours} & RDGSplat & Self & \textbf{22.47} & \textbf{0.741} & \textbf{0.212} & \textbf{24.07} & \textbf{0.792} & \textbf{0.168} & \textbf{26.63} & \textbf{0.874} & \textbf{0.137} \\
\bottomrule[1pt]
\end{tabular}
}
\end{table*}

While AMVA removes the per-viewpoint adaptation, decoding Gaussians from $\mathbf{F}_k$ with RDGD would still require a dense decoding for every target viewpoint. Since all target viewpoints observe the same scene, their Gaussians can share the same positions and differ only in rotation, scale, color and opacity. Therefore, we devise VGM to decode the Gaussians only once from $\mathbf{F}$ and to modulate these attributes for each viewpoint, as illustrated in \cref{fig:vgm}. Specifically, RDGD decodes the shared Gaussians from $\mathbf{F}$ and retains their attributes before activation, while a modulation head $\mathcal{M}$ predicts residuals for viewpoint $k$ from the context images and the viewpoint feature $\mathbf{F}_k$:
\begin{equation}
  \begin{gathered}
    \big\{(\boldsymbol{\mu}_j, \phi(\mathbf{a}_j))\big\}_{j} = \mathcal{D}\big(\mathbf{F}, \{\pi_i\}\big), \\
    \big\{\Delta\mathbf{a}_{k,j}\big\}_{j} = \mathcal{M}\big(\mathbf{F}_k, \mathcal{I}\big),
  \end{gathered}
  \label{eq:modulation_head}
\end{equation}
where $\boldsymbol{\mu}_j$ is the position of the Gaussian at context pixel $j$, $\mathbf{a}_j$ stacks its rotation, scale, color and opacity before activation, and $\phi$ denotes the activations of RDGD. The modulation head sums linear projections of the four layers of $\mathbf{F}_k$ and adds the patch embedding of the context images to supply pixel-level detail. An MLP and a linear layer then map each patch to the residuals of its $p\times p$ pixels, where $p$ is the patch size. The residuals are added to the shared attributes before activation, and the modulated Gaussians are rendered at the target camera:
\begin{equation}
  \begin{gathered}
    \mathbf{g}_{k,j} = \big(\boldsymbol{\mu}_j, \phi(\mathbf{a}_j + \Delta\mathbf{a}_{k,j})\big), \\
    \hat{I}_k = \mathcal{R}\big(\{\mathbf{g}_{k,j}\}_{j}, \pi^{t}_k\big).
  \end{gathered}
  \label{eq:modulation}
\end{equation}
Adding the residuals before activation keeps the modulated attributes valid, e.g., a unit quaternion for rotation, a positive scale and an opacity within $(0,1)$. As a result, each target viewpoint is rendered with its own Gaussians, while the dense decoding is performed only once.

\subsection{Training Objectives}
\label{sec:objectives}

All modules except the frozen foundation model are trained jointly, and the overall objective combines a photometric loss on the supervised target viewpoints with a regularization on the translation corrections:
\begin{equation}
  \begin{gathered}
    \mathcal{L} = \frac{1}{|\mathcal{S}|}\sum_{k\in\mathcal{S}}\big(\mathcal{L}^{k}_{p} + \lambda_{t}\,\mathcal{L}^{k}_{t}\big), \\
    \mathcal{L}^{k}_{p} = \mathrm{MSE}\big(\hat{I}_k, I^{t}_k\big) + \lambda_{p}\,\mathrm{LPIPS}\big(\hat{I}_k, I^{t}_k\big), \\
    \mathcal{L}^{k}_{t} = \frac{1}{|\mathcal{V}_k|}\sum_{v\in\mathcal{V}_k}\frac{\|\delta\mathbf{t}_v\|_2^2}{\|\mathbf{t}_v\|_2^2},
  \end{gathered}
  \label{eq:loss}
\end{equation}
where $\mathcal{S}$ denotes the target viewpoints supervised in a training step, and LPIPS~\citep{zhang2018unreasonable} measures perceptual similarity. The set $\mathcal{V}_k$ contains the camera of target viewpoint $k$ and those of all context images except the first, which defines the world coordinate frame. For each camera $v$, $\delta\mathbf{t}_v$ is the translation correction from the residual pose head, and $\mathbf{t}_v$ is the translation predicted by the frozen camera head. Since each correction is normalized by $\mathbf{t}_v$, the regularization keeps it small relative to the frozen prediction, regardless of the scene scale. We set $\lambda_{p}=0.05$ and $\lambda_{t}=1/3$. The objective uses no ground-truth pose or geometry, and the target images are the only supervision.

\section{Experiments}
\label{sec:exp}

%%%% ---- Table 3 ----
\begin{table*}[t]
\caption{\textbf{Novel view synthesis on Mip-NeRF 360 (32, 64 and 128 views).} The gray row denotes 3DGS optimized on each scene for reference. The other notations are the same as in \cref{tab:dl3dv}.}
\label{tab:mipnerf}
\centering
\setlength{\tabcolsep}{6pt}
\renewcommand{\arraystretch}{1.2}
\resizebox{\linewidth}{!}{
\begin{tabular}{lcc|ccc|ccc|ccc}
\toprule[1pt]
\multirow{2}{*}{\textbf{Method}} & \multirow{2}{*}{\textbf{Init.}} & \multirow{2}{*}{\textbf{Type}}
& \multicolumn{3}{c|}{\textbf{32 views}} & \multicolumn{3}{c|}{\textbf{64 views}} & \multicolumn{3}{c}{\textbf{128 views}} \\
\cmidrule(lr){4-6} \cmidrule(lr){7-9} \cmidrule(lr){10-12}
& & & PSNR $\uparrow$ & SSIM $\uparrow$ & LPIPS $\downarrow$
    & PSNR $\uparrow$ & SSIM $\uparrow$ & LPIPS $\downarrow$
    & PSNR $\uparrow$ & SSIM $\uparrow$ & LPIPS $\downarrow$ \\
\midrule[0.6pt]
\midrule[0.6pt]
\textcolor{gray}{3DGS} & \textcolor{gray}{--} & \textcolor{gray}{Posed} & \textcolor{gray}{21.28} & \textcolor{gray}{0.678} & \textcolor{gray}{0.282} & \textcolor{gray}{24.84} & \textcolor{gray}{0.806} & \textcolor{gray}{0.188} & \textcolor{gray}{27.21} & \textcolor{gray}{0.862} & \textcolor{gray}{0.137} \\
TokenGS w/o TTO & scratch & Posed & 19.77 & 0.507 & 0.569 & 19.76 & 0.510 & 0.564 & 19.92 & 0.517 & 0.561 \\
DA3 & DINOv2 & Sup. & \underline{21.48} & \underline{0.603} & \underline{0.266} & \underline{21.03} & \underline{0.585} & \underline{0.277} & \underline{20.62} & \underline{0.579} & \underline{0.287} \\
YoNoSplat & $\pi^3$ & Sup. & 17.61 & 0.411 & 0.484 & 17.73 & 0.417 & 0.479 & 17.54 & 0.416 & 0.494 \\
ZipSplat w/o TokenBA & DA3-Giant & Sup. & \textbf{22.30} & \textbf{0.606} & \textbf{0.256} & \textbf{22.53} & \textbf{0.620} & \textbf{0.244} & \textbf{22.81} & \textbf{0.634} & \textbf{0.231} \\
WM2.0$^\dagger$ & WM2.0 & Sup. & 16.70 & 0.460 & 0.452 & 17.13 & 0.478 & 0.436 & 16.90 & 0.478 & 0.452 \\
\midrule[0.6pt]
AnySplat & VGGT & Self & 19.10 & 0.537 & 0.322 & 19.91 & 0.551 & 0.302 & 20.03 & 0.556 & 0.302 \\
RDGSplat$^\dagger$ & WM2.0 & Self & \underline{22.63} & \underline{0.707} & \underline{0.211} & \underline{23.22} & \underline{0.721} & \underline{0.197} & \underline{23.38} & \underline{0.717} & \underline{0.198} \\
\rowcolor{gray!12}
\textbf{Ours} & RDGSplat & Self & \textbf{23.68} & \textbf{0.732} & \textbf{0.189} & \textbf{23.99} & \textbf{0.745} & \textbf{0.180} & \textbf{23.56} & \textbf{0.723} & \textbf{0.195} \\
\bottomrule[1pt]
\end{tabular}
}
\end{table*}

%%%% ---- Table 4 ----
\begin{table}[t]
\caption{\textbf{Novel view synthesis on DL3DV and Mip-NeRF 360 (64 views) without target camera alignment.} ZipSplat is evaluated without TokenBA. The other notations are the same as in \cref{tab:dl3dv}.}
\label{tab:predicted}
\centering
\setlength{\tabcolsep}{3pt}
\renewcommand{\arraystretch}{1.2}
\resizebox{\linewidth}{!}{
\begin{tabular}{lc|ccc|ccc}
\toprule[1pt]
\multirow{2}{*}{\textbf{Method}} & \multirow{2}{*}{\textbf{Type}}
& \multicolumn{3}{c|}{\textbf{DL3DV}} & \multicolumn{3}{c}{\textbf{Mip-NeRF 360}} \\
\cmidrule(lr){3-5} \cmidrule(lr){6-8}
& & PSNR $\uparrow$ & SSIM $\uparrow$ & LPIPS $\downarrow$ & PSNR $\uparrow$ & SSIM $\uparrow$ & LPIPS $\downarrow$ \\
\midrule[0.6pt]
ZipSplat$^\dagger$ & Sup. & \textbf{23.82} & \textbf{0.743} & \textbf{0.149} & \textbf{18.71} & \underline{0.463} & \textbf{0.290} \\
WM2.0$^\dagger$ & Sup. & \underline{15.81} & \underline{0.524} & \underline{0.418} & \underline{16.20} & \textbf{0.470} & \underline{0.432} \\
\midrule[0.6pt]
RDGSplat$^\dagger$ & Self & \underline{23.23} & \underline{0.749} & \underline{0.180} & \underline{21.94} & \underline{0.644} & \underline{0.214} \\
\rowcolor{gray!12}
\textbf{Ours} & Self & \textbf{23.84} & \textbf{0.768} & \textbf{0.159} & \textbf{22.72} & \textbf{0.658} & \textbf{0.200} \\
\bottomrule[1pt]
\end{tabular}
}
\end{table}

\subsection{Experimental Setup}
\label{sec:setup}

\textbf{Datasets and evaluation protocol.} We train our model only on DL3DV~\citep{ling2024dl3dv} and evaluate it on three benchmarks: DL3DV with 16, 32 and 64 views, RealEstate10K~\citep{zhou2018stereo} with 6 views, and Mip-NeRF 360~\citep{barron2022mip} with 32, 64 and 128 views.
According to their use of ground-truth poses, the compared methods are divided into posed methods~\citep{xu2025depthsplat, wang2025zpressor, wang2026volsplat, itkin2026globalsplat, ren2026tokengs}, supervised methods~\citep{lin2025depth, ye2025yonosplat, veicht2026zipsplat, team2026hy} and self-supervised methods~\citep{jiang2025anysplat, zheng2026rdgsplat}.
Unless otherwise specified, all methods are evaluated following the protocol of ZipSplat, where each target camera is aligned to its target image with the reconstruction fixed.
Rendering quality is measured by PSNR, SSIM~\citep{wang2004image} and LPIPS~\citep{zhang2018unreasonable}, and latency by the end-to-end time to render all target viewpoints of a scene.

\textbf{Implementation details.} We initialize RDGD, the adapter and the residual pose head from an RDGSplat model trained on DL3DV, and train AMVA and VGM from scratch.
Our model is optimized by AdamW~\citep{loshchilov2019decoupled} for 300k iterations, at a learning rate of $10^{-5}$ for the modules from RDGSplat and $10^{-4}$ for AMVA and VGM.
For the ablation studies, analysis and visualization, our models are trained for 100k iterations, where all other settings are unchanged.
Each iteration samples one scene with 2 to 16 views at a resolution of $224\times224$.
A random number of target viewpoints from this scene share one adaptation.
One of them is rendered and supervised, with the others contributing only their conditions.
At inference, all target viewpoints of a scene share a single adaptation.
All experiments are conducted on a single NVIDIA RTX A6000 GPU.

\subsection{Comparison with State-of-the-Art Methods}
\label{sec:comparison}

\cref{tab:dl3dv} reports the results on DL3DV and RealEstate10K.
On DL3DV, our method outperforms all self-supervised and posed methods on all three metrics, although the latter take ground-truth cameras as input.
Without any ground-truth pose, it still achieves the best results among all methods at 32 views.
RDGSplat and our method are built on the frozen WM2.0 and outperform it substantially on both datasets.
Compared with RDGSplat, which requires one adaptation per target viewpoint, our method performs better in every setting.
Thus, it retains the quality of per-viewpoint adaptation with only one adaptation for each scene.

%%%% ---- Table 5 ----
\begin{table}[t]
\caption{\textbf{Ablation studies of each component.} Row 1 and Row 2 denote the frozen WM2.0 and RDGSplat, respectively. Rows 3 to 5 are initialized from RDGSplat and trained for 100k iterations.}
\label{tab:ablation}
\centering
\setlength{\tabcolsep}{8pt}
\renewcommand{\arraystretch}{1.2}
\resizebox{\linewidth}{!}{
\begin{tabular}{ccc|ccc|c}
\toprule[1pt]
& \textbf{AMVA} & \textbf{VGM} & PSNR $\uparrow$ & SSIM $\uparrow$ & LPIPS $\downarrow$ & Time $\downarrow$ \\
\midrule[0.6pt]
1 & -- & -- & 15.83 & 0.480 & 0.462 & \textbf{2.43s} \\
2 & -- & -- & 21.74 & 0.713 & 0.234 & 22.28s \\
3 & \checkmark & -- & 21.79 & 0.715 & 0.241 & 9.56s \\
4 & -- & \checkmark & 21.58 & 0.706 & 0.241 & 20.12s \\
\rowcolor{gray!12}
5 & \checkmark & \checkmark & \textbf{21.92} & \textbf{0.727} & \textbf{0.225} & 4.12s \\
\bottomrule[1pt]
\end{tabular}
}
\end{table}

To assess generalization beyond the training domain, we further evaluate on Mip-NeRF 360, on which none of the feed-forward methods is trained.
As can be seen from \cref{tab:mipnerf}, our method outperforms all of them at every view count.
Specifically, it surpasses ZipSplat by (1.38~dB, 0.126, 0.067) at 32 views in terms of PSNR, SSIM and LPIPS, respectively.
Moreover, in this setting, it outperforms the per-scene optimized 3DGS.
These results indicate that our method generalizes beyond its training domain.

\subsection{Evaluation without Target Camera Alignment}
\label{sec:predicted}

To evaluate the rendering quality without aligning the target cameras, we further conduct experiments on DL3DV and Mip-NeRF 360, as shown in \cref{tab:predicted}.
Our method outperforms RDGSplat on both datasets, which shows that sharing one adaptation still retains the quality of per-viewpoint adaptation.
Besides, we make comparisons with ZipSplat and obtain comparable PSNR and higher SSIM on DL3DV, as well as better results on Mip-NeRF 360 by a large margin.
Therefore, at 64 views, the advantage of our method does not come from aligning the target cameras.
Nevertheless, our method lags behind ZipSplat in LPIPS on DL3DV.
We attribute this to its training with ground-truth poses, which yields more accurate cameras than ours (evaluated in \mbox{Appendix~\ref{app:noalign}}).

%%%% ---- Figure 5 ----
\begin{figure}[t]
  \centering
  \includegraphics[width=\linewidth]{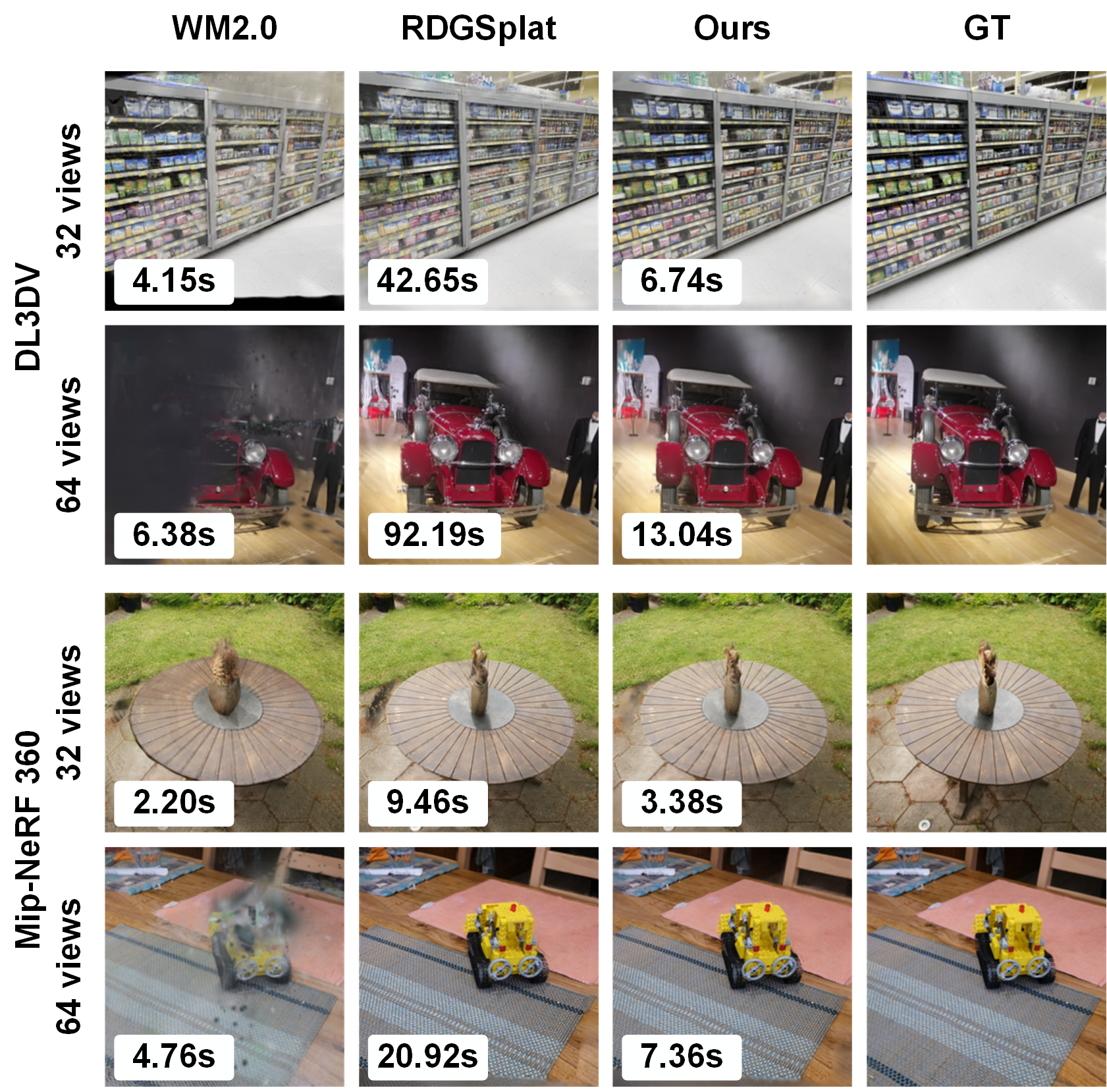}
  \caption{\textbf{Qualitative comparison on DL3DV and Mip-NeRF 360.} Numbers denote the latency of rendering all target viewpoints of each scene from all its input views.}
  \label{fig:qualitative}
\end{figure}

\subsection{Ablation Studies}
\label{sec:ablation}

%%%% ---- Table 6 ----
\begin{table}[t]
\caption{\textbf{Effect of the number of target viewpoints sharing one adaptation on DL3DV (16 views).} ``All'' denotes sharing one adaptation among all target viewpoints of a scene, which is the setting of our method. Our results come from one model trained for 100k iterations.}
\label{tab:shared}
\centering
\setlength{\tabcolsep}{4pt}
\renewcommand{\arraystretch}{1.2}
\resizebox{\linewidth}{!}{
\begin{tabular}{lc|ccc|c}
\toprule[1pt]
\textbf{Method} & \textbf{Shared viewpoints} & PSNR $\uparrow$ & SSIM $\uparrow$ & LPIPS $\downarrow$ & Time $\downarrow$ \\
\midrule[0.6pt]
RDGSplat$^\dagger$ & 1 & 21.74 & 0.713 & 0.234 & 22.28s \\
Ours & 1 & 22.24 & 0.729 & 0.219 & 22.83s \\
\midrule[0.6pt]
Ours & 4 & 22.06 & 0.722 & 0.225 & 8.59s \\
Ours & 8 & 21.92 & 0.716 & 0.229 & 6.24s \\
Ours & 16 & 21.87 & 0.717 & 0.230 & 5.04s \\
Ours & 32 & 21.88 & 0.721 & 0.228 & 4.54s \\
\rowcolor{gray!12}
Ours & All & 21.92 & 0.727 & 0.225 & 4.12s \\
\bottomrule[1pt]
\end{tabular}
}
\end{table}

We conduct ablation studies on DL3DV with 16 views, as shown in \cref{tab:ablation}.
Firstly, we discard both modules and adopt per-viewpoint adaptation in Row 2 as the baseline.
When we add AMVA alone, the latency is greatly reduced with comparable quality.
With VGM alone in Row 4, the shared Gaussians are decoded from the frozen context representation, while a separate adaptation is performed for each target viewpoint to predict its modulation.
This variant only slightly reduces the latency and degrades all three metrics compared with the baseline.
With both modules, our method achieves the best quality.
Besides, it runs 5.4 times faster than the baseline, with less than twice the latency of the frozen WM2.0.
This demonstrates that AMVA and VGM eliminate the per-viewpoint adaptation and dense decoding, respectively, and are complementary.

%%%% ---- Figure 6 ----

\subsection{Analysis of Shared Adaptation}
\label{sec:shared}

\begin{figure}[t]
  \centering
  \includegraphics[width=\linewidth]{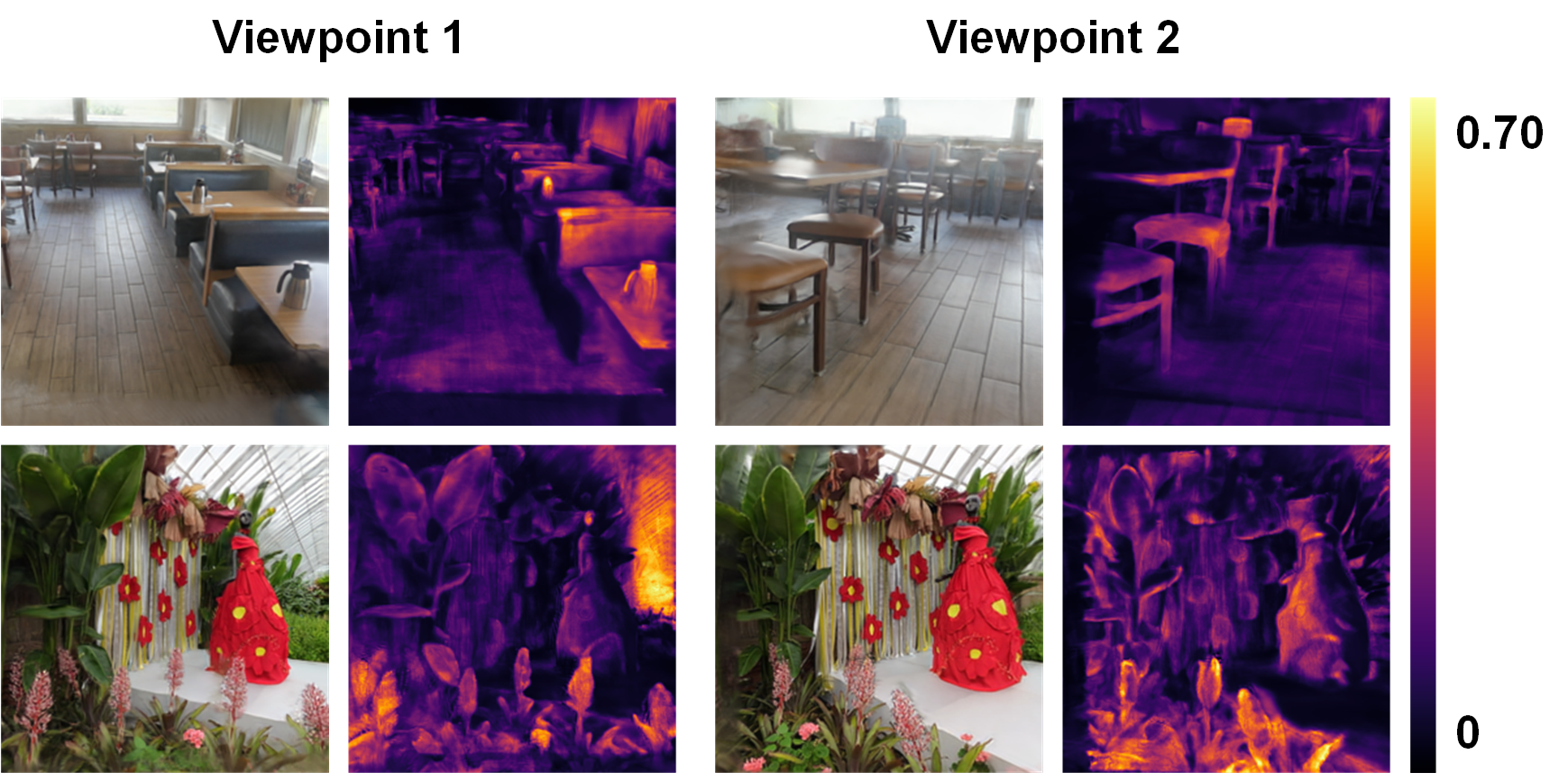}
  \caption{\textbf{Visualization of viewpoint-wise opacity modulation on DL3DV.} Each heatmap colors every Gaussian by the absolute deviation of its opacity from the average over all target viewpoints.}
  \label{fig:modulation}
\end{figure}

In \cref{tab:shared}, we present how the number of target viewpoints sharing one adaptation affects the quality and latency on DL3DV with 16 views.
With one viewpoint per adaptation, our method has a latency close to that of RDGSplat, as both adapt the representation once for each target viewpoint.
As the number grows, the latency first drops sharply from 22.83~s to 8.59~s with 4 viewpoints and finally reaches 4.12~s with all target viewpoints.
Meanwhile, this sharing lowers the quality compared with one viewpoint per adaptation.
Nevertheless, our method outperforms RDGSplat on all three metrics with any number of shared viewpoints.
Hence, in consideration of both quality and latency, we finally choose to adapt the representation once per scene.

\subsection{Visualization Results}
\label{sec:visualization}

\cref{fig:qualitative} provides qualitative comparisons on DL3DV and Mip-NeRF 360.
It can be seen that WM2.0 leaves large regions empty and breaks objects apart, e.g., the left part of the second row and the toy bulldozer in the last row.
RDGSplat fills these regions but blurs fine structures, such as the products on the shelves.
In contrast, our method renders sharper details than both methods, producing results closest to the ground truth.
The last two rows show this advantage on Mip-NeRF 360, which is unseen during training.
More qualitative comparisons are provided in \mbox{Appendix~\ref{app:visualization}}.

\subsection{Analysis of Viewpoint-wise Modulation}
\label{sec:modulation}

We visualize the opacity deviation of each Gaussian from its average over all target viewpoints of the scene, as shown in \cref{fig:modulation}.
In each heatmap, the deviations are large in a few regions and small elsewhere.
Moreover, the regions with large deviations vary with the viewpoint.
For example, the red sculpture in the second scene is visible from both viewpoints but shows large deviations only in Viewpoint~2.
These observations suggest that VGM adjusts the opacity of the shared Gaussians in a few viewpoint-dependent regions.
Each modulated attribute is analyzed in \mbox{Appendix~\ref{app:attributes}}.

\section{Conclusion}
\label{sec:conclusion}

In this work, we present VDASplat, a feed-forward framework that reduces the per-viewpoint cost of adapting a frozen 3D foundation model by decoupling adaptation from rendering.
Specifically, AMVA adapts the frozen backbone once for all target viewpoints, and VGM modulates the shared Gaussians for each viewpoint.
Thus, our method attains the rendering quality of per-viewpoint adaptation at a fraction of its latency, without fine-tuning the foundation model or using ground-truth poses.
Extensive experiments demonstrate that it achieves higher rendering quality than feed-forward methods taking ground-truth cameras as input and generalizes beyond its training domain.

% Unnumbered sections required by ICML 2027 before the references; they do not count toward the 8-page limit.
% Acknowledgements appear only in the camera-ready version:
% \section*{Acknowledgements}
% arXiv: the AI Disclosure Statement and the Impact Statement belong to the ICML submission only
% \clearpage  % start the statements on a new page (in two-column mode \newpage would only move to the next column)
% \input{sec/5b_ai_statement}
% \input{sec/5c_impact_statement}

\bibliography{main}
\bibliographystyle{icml2027}

%%%%%%%%% APPENDIX (same PDF as the main body; unlimited pages; submission PDF at most 50 MB, camera-ready 20 MB)
% the appendix starts on a new page under a centered title (not \icmltitle, which would reset the PDF title)
\twocolumn[{\centering\Large\bfseries Appendix\par}\vskip 0.3in]
\appendix
%%%%%%%% APPENDIX of VDASplat (same file name as VDASplat_ICML2027_Main/sec/6_supple.tex; figures in imgs_supple/)
%%%%%%%% Sections follow the order of the main text; each one extends a single main-text section.

\section{Implementation Details}
\label{app:impl}

%%%% ---- Tables 7 and 8 ----
\begin{table}[t]
\caption{\textbf{Network hyperparameters of our method.}}
\label{tab:impl_net}
\centering
\small
\setlength{\tabcolsep}{5pt}
\renewcommand{\arraystretch}{1.15}
\begin{tabular}{ll}
\toprule[1pt]
Patch size $p$ & 14 \\
Channels of $\mathbf{C}_k$ & 153 \\
AMVA (width, heads, MLP ratio) & 256, 4, 4 \\
Modulation head (width, MLP ratio) & 512, 2 \\
Maximum Gaussian scale & 0.3 \\
\bottomrule[1pt]
\end{tabular}
\end{table}

\begin{table}[t]
\caption{\textbf{Training hyperparameters of our method.}}
\label{tab:impl_train}
\centering
\small
\setlength{\tabcolsep}{5pt}
\renewcommand{\arraystretch}{1.15}
\begin{tabular}{ll}
\toprule[1pt]
Training data & 3,063 DL3DV scenes \\
Viewpoints sharing an adaptation & uniform in $\{1, \dots, 16\}$ \\
AdamW $(\beta_1, \beta_2)$ & $(0.9, 0.95)$ \\
Weight decay & 0.05 \\
Learning rate warmup & linear, 2k iterations \\
Learning rate decay & cosine, to 1\% of the peak \\
\bottomrule[1pt]
\end{tabular}
\end{table}

The hyperparameters of the network and the training are summarized in \cref{tab:impl_net,tab:impl_train}, respectively.
The aggregator of AMVA contains one transformer block for self-attention within each viewpoint and another for self-attention across viewpoints.
The decoder of AMVA encodes patch positions in the cross-attention with the 2D rotary position embedding of the backbone, which extends RoPE~\citep{su2024roformer} to image coordinates.
Note that the last layer of $\mathrm{MLP}^{r}_{o}$ in \cref{eq:decoder} is initialized to zero, which makes each viewpoint feature $\mathbf{F}_k$ identical to $\mathbf{F}$ at the beginning of training.
As for VGM, the modulation head predicts 11 residuals for each pixel, i.e., 4 for the rotation quaternion, 3 for the log scale, 3 for the color and 1 for the opacity.
Its output layer is initialized with zero bias and weights drawn from $\mathcal{N}(0, 10^{-6})$, so that the modulated Gaussians initially stay close to the shared ones decoded by RDGD.
Unlike WM2.0~\citep{team2026hy} and RDGSplat~\citep{zheng2026rdgsplat}, which merge the Gaussians within voxels, we keep one Gaussian for each context pixel.
In this case, each Gaussian takes the merging weight predicted by RDGD as its opacity.

Following NAS3R~\citep{huang2026none}, we take the two end frames of an interval in a scene and 14 frames inside it as context views, and then drop a random number of the inner frames.
The interval length is sampled uniformly between 15 frames and an upper limit, which grows linearly from 15 to 450 frames over the first half of training.
Finally, 16 target viewpoints are drawn at random from the same interval.

\section{Evaluation Protocol}
\label{app:protocol}

%%%% ---- Table 9 ---- (the 64-view settings are in Table 4 of the main paper)
\begin{table*}[t]
\caption{\textbf{Novel view synthesis on DL3DV (16 and 32 views) and Mip-NeRF 360 (32 views) without target camera alignment.} The notations are the same as in \cref{tab:predicted}.}
\label{tab:noalign_more}
\centering
\setlength{\tabcolsep}{5pt}
\renewcommand{\arraystretch}{1.2}
\resizebox{\linewidth}{!}{
\begin{tabular}{lc|cccc|cccc|cccc}
\toprule[1pt]
\multirow{2}{*}{\textbf{Method}} & \multirow{2}{*}{\textbf{Type}}
& \multicolumn{4}{c|}{\textbf{DL3DV 16 views}} & \multicolumn{4}{c|}{\textbf{DL3DV 32 views}} & \multicolumn{4}{c}{\textbf{Mip-NeRF 360 32 views}} \\
\cmidrule(lr){3-6} \cmidrule(lr){7-10} \cmidrule(lr){11-14}
& & PSNR $\uparrow$ & SSIM $\uparrow$ & LPIPS $\downarrow$ & Time $\downarrow$ & PSNR $\uparrow$ & SSIM $\uparrow$ & LPIPS $\downarrow$ & Time $\downarrow$ & PSNR $\uparrow$ & SSIM $\uparrow$ & LPIPS $\downarrow$ & Time $\downarrow$ \\
\midrule[0.6pt]
ZipSplat$^\dagger$ & Sup. & \textbf{22.03} & \textbf{0.696} & \textbf{0.204} & \underline{4.94s} & \textbf{23.25} & \textbf{0.732} & \textbf{0.168} & \underline{11.33s} & \textbf{18.93} & \textbf{0.474} & \textbf{0.293} & \underline{10.83s} \\
WM2.0$^\dagger$ & Sup. & \underline{15.25} & \underline{0.488} & \underline{0.440} & \textbf{2.43s} & \underline{15.59} & \underline{0.510} & \underline{0.429} & \textbf{3.65s} & \underline{15.65} & \underline{0.448} & \underline{0.450} & \textbf{2.29s} \\
\midrule[0.6pt]
RDGSplat$^\dagger$ & Self & \underline{20.78} & \underline{0.660} & \underline{0.247} & \underline{22.28s} & \underline{22.29} & \underline{0.714} & \underline{0.204} & \underline{43.58s} & \underline{21.27} & \underline{0.622} & \underline{0.228} & \underline{9.42s} \\
\rowcolor{gray!12}
\textbf{Ours} & Self & \textbf{21.51} & \textbf{0.691} & \textbf{0.225} & \textbf{4.12s} & \textbf{22.93} & \textbf{0.738} & \textbf{0.183} & \textbf{6.83s} & \textbf{22.27} & \textbf{0.630} & \textbf{0.212} & \textbf{3.43s} \\
\bottomrule[1pt]
\end{tabular}
}
\end{table*}

We adopt the view indices released by ZipSplat~\citep{veicht2026zipsplat} for all three benchmarks.
On DL3DV, every eighth frame of the 140 test scenes is a target viewpoint, which gives 38 to 55 targets per scene and 6,187 in total.
The context views come from the remaining frames, and the targets are shared by the settings with 16, 32 and 64 views.
On Mip-NeRF 360, each of the six scenes (bicycle, bonsai, counter, garden, kitchen and room) has eight target viewpoints, which are likewise shared by the settings with 32, 64 and 128 views.
On RealEstate10K, the index contains 1,600 scenes, each with six context views and eight target viewpoints.
All renderings are scored at $252\times252$ against the target images, which are resized with antialiased bilinear interpolation and then center-cropped.
Each metric is averaged first over the targets of a scene and then over the scenes.
The methods quoted from ZipSplat encode their inputs at their own training resolutions, while the reproduced methods and ours take $252\times252$ inputs.

For target camera alignment, ZipSplat first selects a translation scale for each scene among nine log-spaced values in $[0.5, 2]$, and then refines each 6-DoF target pose by coarse-to-fine Levenberg--Marquardt optimization.
For the results quoted from ZipSplat, this alignment starts from the ground-truth target cameras, whereas for WM2.0, RDGSplat and our method, it starts from the target cameras predicted by each method.

Among the reproduced methods, RDGSplat is trained on the same scenes as ours, while ZipSplat is run with its released $252\times252$ checkpoint.
Without target camera alignment, ZipSplat predicts the Gaussians from the context views alone and estimates the target cameras by running its backbone and camera head on the context and target images together.
A similarity transform, fitted between the two predictions of the context cameras, then maps the target poses into the frame of the Gaussians.
For all methods, the latency excludes data loading and target camera alignment, while for ZipSplat it covers both of these predictions.

\section{More Comparisons without Target Camera Alignment}
\label{app:noalign}

\cref{tab:noalign_more} extends the comparison of \cref{tab:predicted} to fewer input views.
Our method outperforms RDGSplat on all three metrics in every setting.
Compared with ZipSplat, it performs substantially better on Mip-NeRF 360 but trails on DL3DV, except in SSIM at 32 views.
It can be seen from \cref{tab:predicted,tab:noalign_more} that, on DL3DV, our method steadily gains on ZipSplat in every metric from 16 to 64 views.
In addition, it runs faster than ZipSplat and RDGSplat in every setting of \cref{tab:noalign_more}, with less than twice the latency of WM2.0.

%%%% ---- Table 10 ----
\begin{table}[t]
\caption{\textbf{Pose accuracy on DL3DV (64 views).} Ours denotes the frozen camera head of WM2.0 that our method uses, and the results of the other methods are quoted from ZipSplat.}
\label{tab:pose_auc}
\centering
\small
\setlength{\tabcolsep}{8pt}
\renewcommand{\arraystretch}{1.15}
\begin{tabular}{l|ccc}
\toprule[1pt]
\multirow{2}{*}{\textbf{Method}} & \multicolumn{3}{c}{\textbf{AUC} $\uparrow$} \\
\cmidrule(lr){2-4}
& $1^\circ$ & $3^\circ$ & $5^\circ$ \\
\midrule[0.6pt]
AnySplat & 0.071 & 0.357 & 0.550 \\
YoNoSplat & 0.466 & 0.754 & 0.842 \\
DA3 & \textbf{0.930} & \textbf{0.969} & \textbf{0.980} \\
ZipSplat w/o TokenBA & \underline{0.827} & \underline{0.920} & \underline{0.948} \\
\rowcolor{gray!12}
\textbf{Ours} & 0.618 & 0.817 & 0.881 \\
\bottomrule[1pt]
\end{tabular}
\end{table}

Because these comparisons use predicted rather than aligned target cameras, we further evaluate the camera head of WM2.0 on DL3DV with 64 views, following the pose protocol of ZipSplat.
Each pair of context views is scored by the larger of its relative rotation and translation direction errors, and the AUC at $1^\circ$, $3^\circ$ and $5^\circ$ is computed over all pairs of all scenes.
As shown in \cref{tab:pose_auc}, this camera head falls behind those of ZipSplat and DA3 at all three thresholds, with the largest gap at $1^\circ$.
Since our method takes the rotations of its rendering cameras from this head and only corrects their translations, this gap is consistent with our shortfall relative to ZipSplat on DL3DV in \cref{tab:predicted,tab:noalign_more}.

\section{Analysis of Aggregation Strategies}
\label{app:aggregation}

%%%% ---- Table 11 ---- (12-26, aligned, DL3DV 540 ctx16, 140 scenes, 100k)
\begin{table}[t]
\caption{\textbf{Analysis of aggregation strategies on DL3DV (16 views).} Both models are initialized from RDGSplat and trained for 100k iterations.}
\label{tab:aggregation}
\centering
\small
\setlength{\tabcolsep}{8pt}
\renewcommand{\arraystretch}{1.15}
\begin{tabular}{l|ccc}
\toprule[1pt]
\textbf{Aggregation} & PSNR $\uparrow$ & SSIM $\uparrow$ & LPIPS $\downarrow$ \\
\midrule[0.6pt]
Average & 21.57 & 0.713 & 0.236 \\
\rowcolor{gray!12}
\textbf{AMVA (Ours)} & \textbf{21.92} & \textbf{0.727} & \textbf{0.225} \\
\bottomrule[1pt]
\end{tabular}
\end{table}

In \cref{tab:aggregation}, we study the effect of aggregating the conditions adaptively in AMVA.
Following the naive approach in \cref{sec:amva}, we train a variant that averages the conditions of all target viewpoints into a single condition.
The variant retains VGM and the decoder of AMVA, and thus differs from our method only in how the single condition is formed.
It lags behind our method by (0.35~dB, 0.014, 0.011) in PSNR, SSIM and LPIPS, respectively.
This indicates that the adaptive aggregation can better exploit the conditions of different target viewpoints for the shared adaptation.

\section{More Visualization Results}
\label{app:visualization}

\begin{figure*}[t]
  \centering
  \includegraphics[width=\linewidth]{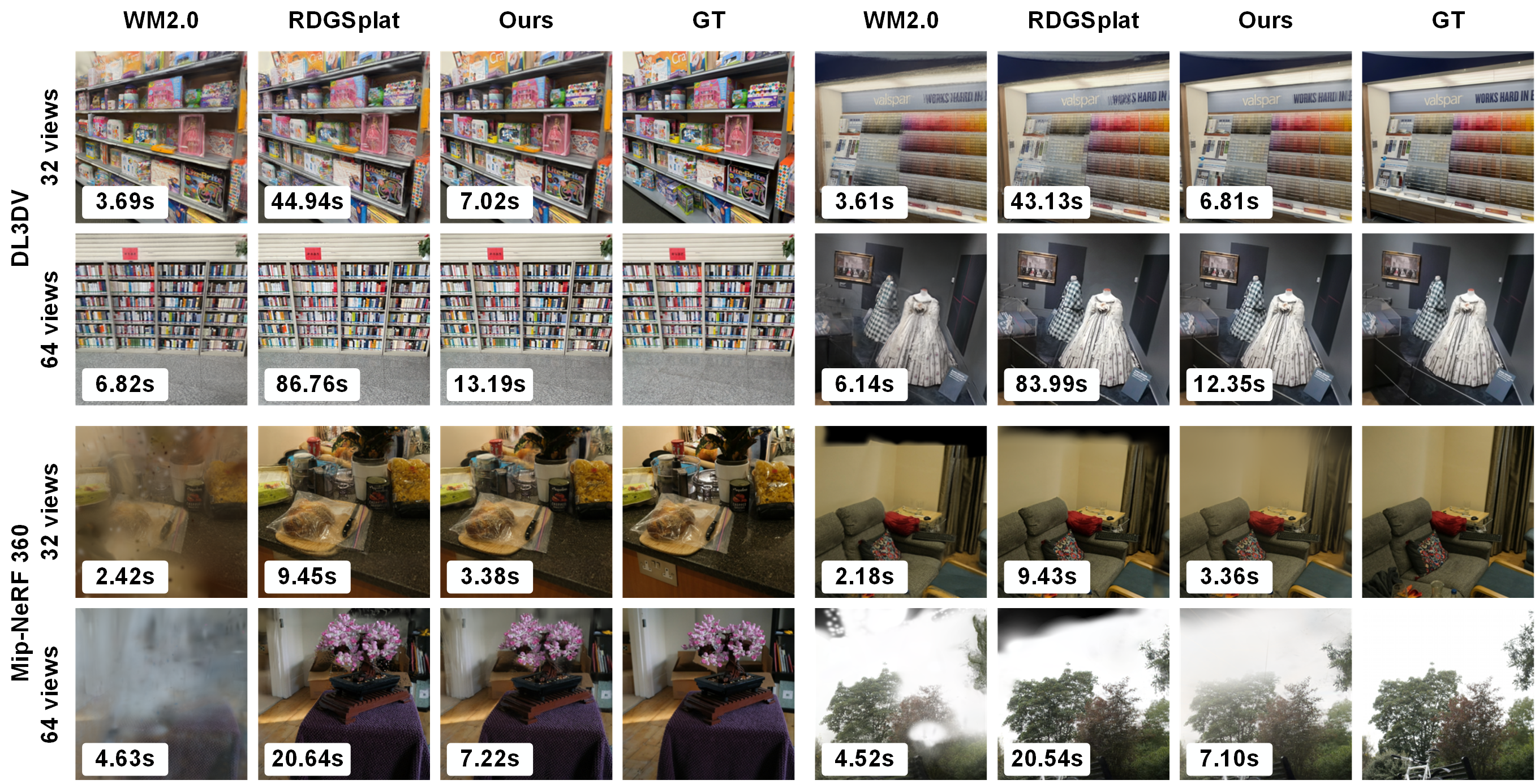}
  \caption{\textbf{More qualitative comparisons on DL3DV and Mip-NeRF 360.} Numbers denote the latency defined in \cref{fig:qualitative}.}
  \label{fig:more_qualitative}
\end{figure*}

More visualization results on DL3DV and Mip-NeRF 360 are provided in \cref{fig:more_qualitative}.
It can be seen that WM2.0 runs the fastest but renders blurry images, especially in the counter and bonsai scenes, where the objects can hardly be recognized.
RDGSplat recovers these objects but is much slower than the other two methods.
In comparison, our method matches the rendering quality of RDGSplat, while its latency stays close to that of WM2.0.

\section{Analysis of Modulated Attributes}
\label{app:attributes}

%%%% ---- Table 12 ---- (12-17 visual_fig6.py fig6_attr run, 100k model, DL3DV 540 ctx32, predicted target cameras)
\begin{table*}[t]
\caption{\textbf{Analysis of modulated attributes on DL3DV (32 views).} In each row, the modulation of the listed attribute is averaged over all target viewpoints of a scene. The first two scenes are those in \cref{fig:modulation}.}
\label{tab:attributes}
\centering
\setlength{\tabcolsep}{5pt}
\renewcommand{\arraystretch}{1.2}
\resizebox{\linewidth}{!}{
\begin{tabular}{l|ccc|ccc|ccc|ccc}
\toprule[1pt]
\multirow{2}{*}{\textbf{Averaged attribute}} & \multicolumn{3}{c|}{\textbf{06da7966}} & \multicolumn{3}{c|}{\textbf{0569e83f}} & \multicolumn{3}{c|}{\textbf{032dee9f}} & \multicolumn{3}{c}{\textbf{073f5a9b}} \\
\cmidrule(lr){2-4} \cmidrule(lr){5-7} \cmidrule(lr){8-10} \cmidrule(lr){11-13}
& PSNR $\uparrow$ & SSIM $\uparrow$ & LPIPS $\downarrow$ & PSNR $\uparrow$ & SSIM $\uparrow$ & LPIPS $\downarrow$ & PSNR $\uparrow$ & SSIM $\uparrow$ & LPIPS $\downarrow$ & PSNR $\uparrow$ & SSIM $\uparrow$ & LPIPS $\downarrow$ \\
\midrule[0.6pt]
\rowcolor{gray!12}
None & 21.00 & 0.674 & 0.267 & 21.06 & 0.655 & 0.193 & 27.36 & 0.891 & 0.097 & 17.54 & 0.348 & 0.394 \\
\midrule[0.6pt]
Opacity & 15.43 & 0.559 & 0.496 & 16.33 & 0.386 & 0.473 & 18.61 & 0.669 & 0.327 & 14.58 & 0.244 & 0.634 \\
Scale & 19.39 & 0.635 & 0.355 & 19.79 & 0.593 & 0.260 & 24.03 & 0.821 & 0.172 & 17.16 & 0.337 & 0.463 \\
Color & 20.89 & 0.667 & 0.282 & 20.87 & 0.643 & 0.206 & 27.12 & 0.875 & 0.131 & 17.48 & 0.343 & 0.398 \\
Rotation & 20.99 & 0.675 & 0.273 & 21.05 & 0.654 & 0.196 & 27.31 & 0.891 & 0.098 & 17.54 & 0.348 & 0.396 \\
\midrule[0.6pt]
All residuals & 14.28 & 0.538 & 0.527 & 11.64 & 0.248 & 0.611 & 8.91 & 0.389 & 0.461 & 12.24 & 0.210 & 0.650 \\
\bottomrule[1pt]
\end{tabular}
}
\end{table*}

To evaluate the effectiveness of modulating each attribute, we set its value at every target viewpoint to the average over all target viewpoints of the scene, without retraining the model.
As shown in \cref{tab:attributes}, the opacity has the largest effect among the four attributes in every scene, followed by the scale.
By contrast, the quality changes only slightly when the color or the rotation is averaged.
These results indicate that VGM adapts the shared Gaussians to each viewpoint mainly through their opacity and scale.
Moreover, when the residuals of all attributes are averaged, the quality drops sharply, which shows that the rendering of every viewpoint relies heavily on its own modulation.
   % appendix figures go in imgs_supple/

\end{document}